%% file: main.tex
\documentclass[10pt,twocolumn,letterpaper]{article}

\usepackage[margin=0.75in,columnsep=0.3in]{geometry}
\usepackage[T1]{fontenc}
\usepackage{times}
\usepackage{amsmath,amssymb}
\usepackage{booktabs,multirow,array}
\usepackage{graphicx}
\usepackage{xcolor}
\usepackage{tikz}
\usetikzlibrary{positioning,arrows.meta,fit,calc}
\usepackage{pgfplots}
\pgfplotsset{compat=1.17}
\usepgfplotslibrary{groupplots,fillbetween}
\usepackage[numbers,sort&compress]{natbib}
\usepackage[hidelinks]{hyperref}
\usepackage{cleveref}
\usepackage{microtype}

\newcommand{\ours}{\textsc{Blue-Decide-2B}}     
\newcommand{\gen}{\textsc{Blue-Warehouse-2B}}        
\newcommand{\pmsd}[2]{#1{\scriptsize$\pm$#2}}
\newcommand{\q}[1]{\texttt{\detokenize{#1}}}
\newcommand{\optend}{\texttt{<|option\_end|>}}
\newcommand{\decide}{\texttt{<|decide|>}}

\title{\Large\bfseries Blue-Decide-2B: A Single-Pass Decision Model for Multi-Question\\
Warehouse CCTV Monitoring}
\author{%
  \begin{tabular}{c}
    Sahil Chachra \quad Akash James \quad Shubham Baid \quad Sreyas K \\[2pt]
    Aakash Asim Roy \quad Kunal Kislay \quad Nishant Sinha \\[6pt]
    {\normalsize KGraph AI Solutions Pvt.\ Ltd., Bangalore, India 560016}
  \end{tabular}%
}
\date{}

\begin{document}
\maketitle

\input{sections/abstract}
\input{sections/introduction}
\input{sections/related}
\input{sections/task_data}
\input{sections/method}
\input{sections/setup}
\input{sections/results}
\input{sections/ablations}
\input{sections/discussion}

{\small
\bibliographystyle{plainnat}
\bibliography{references}
}

\end{document}

%% file: sections/abstract.tex
\begin{abstract}
Monitoring warehouse video can be cast as a fixed checklist of yes/no questions asked about every short
event: is anyone standing on cargo, is a box being thrown, is a pallet jack in use. Small vision-language
models (VLMs) are usually fine-tuned to answer such checklists as generated text. We build
Blue-Decide-2B, a single-pass decision model on Qwen3.5-2B, a hybrid Gated DeltaNet/attention VLM: it reads an event's frames and up to
ten questions once, and a pointer head returns one probability per question without generating any text.
We compare it with a generative fine-tune of the same backbone, both served in FP8 by vLLM, first on the
validation set used for model selection and then on 120 held-out events (515 human-verified judgements,
37 new question wordings), with three training seeds for the decision model. On validation the decision
model looks clearly better: it catches 162 instead of 136 of 211 positives at 24 false alarms, with an area
under the ROC curve (AUROC) of 0.937 vs 0.905. On the held-out events this advantage does not replicate:
AUROC is 0.827 vs 0.819 with focused prompts and 0.793 vs 0.818 with the multi-key JSON prompt (decision
model: mean of three seeds), and every per-seed 95\% interval for the difference includes zero. What holds
is cost: against the JSON-prompted model, which writes a short description before its answers, the
decision model answers an event in 0.166\,s instead of 0.592\,s and serves 2.1$\times$ more events per
second. Validation ablations show that the validation advantage did not come from the pointer head or from
label cleaning, and that answering all questions in one pass changes 1.8\% of verdicts under reordering.
For checklist monitoring, deciding is a cheaper way to reach the accuracy we measured for generation, not a
more accurate one, and validation gains for such models should be confirmed on held-out data with several
seeds.
\end{abstract}

%% file: sections/introduction.tex
\section{Introduction}
\label{sec:intro}

Fixed cameras in warehouses record a steady stream of short events: a truck being unloaded, a worker
climbing onto a stack of boxes, a pallet jack in use. Most of what an operator wants from this footage is
a set of binary decisions about each event, drawn from a fixed checklist of operational and safety
questions. Two properties make the task hard. The events that matter are rare: on most questions only a
small fraction of events are positive, and a missed positive costs more than a false alarm. And the
checklist runs on every event from every camera, so the cost per event decides how many cameras one GPU
can serve.

Small VLMs fine-tuned on domain data fit this setting: compact VLMs adapted with low-rank adaptation
(LoRA)~\citep{hu2022lora} perform on par with or better than established approaches on surveillance
clips~\citep{borodin2025compact}, and a 2B model detects safety violations in mining
footage~\citep{wu2025monitorvlm}.
These models are trained and served generatively: they read the frames and a prompt, then write their
verdicts as text, often as schema-constrained JSON. For a checklist this has two drawbacks. The verdict
is a token; a score can be read from its probability, but it is coarse, so moving the operating point
toward recall is awkward. And every
answer is decoded token by token after the input has been read, so the model pays a sequential decoding
cost for output that is, in the end, a handful of booleans.

\emph{Decision models} take the opposite route~\citep{zhu2026videojev,yu2026visualjev,geuter2026innerjev}.
The candidate answers are written into the input, the model reads everything in one forward pass, and a
head scores each option from the hidden states at marker tokens. Whether such heads are \emph{more
accurate} than a comparable generative readout is contested: Visual Jev~\citep{yu2026visualjev} finds a
typed head tied with a language-model-head readout, and an audit of early decision-model papers finds
their advantages mostly in latency and cost~\citep{tang2026audit}.

We study this question on a real checklist task with a 2B VLM. We adapt the pointer head of
VideoJev~\citep{zhu2026videojev} to Qwen3.5-2B~\citep{qwen35}, a hybrid of Gated DeltaNet and attention layers, to
events of up to 13 frames, and to up to ten questions answered in one pass, and we compare it with a
generative fine-tune of the same backbone under matched serving conditions. Our evaluation has two stages.
On the validation set used for model selection, the decision model is clearly ahead. We then evaluate on
the 120 other events of our golden evaluation set, which were never used for training or model selection,
with free-form question wording and three training seeds,
and find that the accuracy advantage does not carry over, while the cost advantage does. Our contributions
are:

\begin{itemize}
  \item \textbf{\ours{}, a decision model for multi-frame, multi-question monitoring on a hybrid 2B VLM},
  served in
  vLLM as a pooling model with FP8 weights and no engine changes (\cref{sec:method}).
  \item \textbf{A matched comparison with a held-out check} (\cref{sec:results}). Same backbone, GPU,
  engine and precision; different training corpora. On validation the decision model catches 162 instead
  of 136 of 211 positives at 24 false alarms; on 515 held-out judgements we detect no difference in how
  the two models rank events, while the decision model is 3.6$\times$ faster per event and has
  2.1$\times$ the throughput of the JSON-prompted generative model.
  \item \textbf{A decomposition of the validation advantage} (\cref{sec:ablations}): it does not come
  from the pointer head or from label cleaning, and a linear probe on the frozen backbone already covers
  about half of the decision model's lead over the generative model.
  \item \textbf{A measurement of cross-question order effects} in a joint-pass decision model on a hybrid
  backbone, where attention masks cannot isolate questions (\cref{sec:order}).
\end{itemize}

%% file: sections/related.tex
\section{Related work}
\label{sec:related}
\paragraph{Decision models.}
Single-pass decision models score a fixed set of candidate answers from one forward pass instead of
generating them. VideoJev~\citep{zhu2026videojev} places an \optend{} marker after each candidate and a
\decide{} marker after the list, and scores each candidate with a pointer head over the two marker states;
we adopt its head and sequence layout. Visual Jev~\citep{yu2026visualjev} shares one visual prefix across
many questions and finds a typed head no more accurate than a language-model-head readout. Open-Jev~\citep{ren2026openjev}
reports 4.9$\times$ lower latency than generating the same verdict. Releasing the Inner Jev~\citep{geuter2026innerjev}
and AnyJev~\citep{zhang2026anyjev} read decisions from option-token logits with few or no new parameters, and
Our Own Jev~\citep{weng2026ownjev} uses a LoRA plus pointer head for text judging. An audit of early papers in
this line~\citep{tang2026audit} finds their gains mostly in latency and cost, not accuracy. Older relatives
attach classification heads to decoder states~\citep{li2023lsllama}. Our held-out results
(\cref{sec:heldout}) reach the same conclusion as the audit on a vision task, and our ablations
(\cref{sec:ablations}) explain where a validation-set advantage came from.

\paragraph{VLMs for surveillance and industrial safety.}
Video anomaly detection moved from CLIP adapters with a score head~\citep{wu2024vadclip} to training-free
LLM pipelines~\citep{zanella2024lavad}. Compact VLMs adapted with LoRA perform on par with or better than established approaches on surveillance
clips~\citep{borodin2025compact}. MonitorVLM~\citep{wu2025monitorvlm} and its deployed
successor~\citep{wu2026monitorvlmv2} detect safety violations in mining closed-circuit television (CCTV) footage with a 2B model, the latter
collapsing decoding to one rule-ID token. SteelBench~\citep{yarrabothula2026steelbench} shows that
unreviewed VLM-generated labels inflate measured accuracy; all labels we evaluate on are human-verified.
We know of no prior work on a multi-question operational checklist for warehouse video.

\paragraph{Generative VLMs as classifiers, calibration and bias.}
Generative VLMs underperform simple classifiers on image classification although their hidden states hold
the needed information~\citep{zhang2024vlmclassify}, which our frozen-probe result echoes. Calibration of
neural networks~\citep{guo2017calibration} and of its estimators~\citep{roelofs2022ece} is well studied; we
report expected calibration error (ECE). Yes/no VLM answers carry a documented bias~\citep{li2023pope}, and option order
changes LLM answers~\citep{pezeshkpour2023order,zheng2024selectors,zhao2021calibrate}. Format constraints such
as JSON also change answers~\citep{tam2024format}. We measure order effects across \emph{questions} in one
pass rather than across options in one question.

\paragraph{Serving.}
Prefill is compute-bound and decoding is memory-bound~\citep{patel2024splitwise,zhong2024distserve};
PrefillOnly~\citep{du2025prefillonly} targets workloads that need only the prefill, as ours does. We serve
both models with vLLM~\citep{kwon2023vllm}. FP8 weights are close to lossless for LLMs~\citep{kurtic2025bf16},
while low-bit quantization damage concentrates on rare inputs~\citep{hooker2019forget}.

%% file: sections/task_data.tex
\section{Task and data}
\label{sec:data}

\paragraph{Task.}
An \emph{event} is a short clip from one fixed camera, sampled as 1--13 frames (median 8) and resized to
fit $640\times640$ without upscaling. Each event comes with the subset of a 20-question checklist that
applies to its scene, 1--10 questions per event (median 7). Every question is a yes/no question about
the event as a whole, for example \emph{``Is anyone sitting, standing, or lying on a box, pallet,
railing, stool, or the truck bed instead of the floor?''} The output is one verdict per question; for the decision model it is also a probability.

\paragraph{Dataset.}
All data is our own curated, closed-source dataset of warehouse video events. All labels are verified by
human annotators. An event is one short clip, and it carries several labelled yes/no judgements, one per
question asked about it. In all, the dataset has 1,036 events and 5,958 judgements. Models are trained on
807 events (4,800 judgements) and evaluated on a golden set of 229 events (1,158 judgements) in two parts:
the validation part (109 events, 643 judgements), on which model variants and thresholds were selected, and
120 further events (515 judgements) that were never used for training or selection, referred to below as
the held-out events. The generative baseline (\cref{sec:baseline}) uses the same split: the training events supply 8,400 of its
training rows and the validation events supply 1,136 of its validation rows, so neither model was trained
on validation events.

\paragraph{Decision labels.}
The generative baseline (\cref{sec:baseline}) was trained on a multi-format corpus in which the same
event and question can appear several times: as a focused yes/no question, inside a multi-key JSON
answer, or with an explanation. We build the decision dataset by collecting every verdict for each
(event, question) pair. In 424 of 4,847 training pairs (8.7\%) these verdicts disagree, 377 of them between
the multi-key JSON form and the focused questions. Our default \emph{cleaned} policy lets focused verdicts
overrule JSON ones and drops pairs whose focused verdicts disagree; this removes the other 47 pairs and leaves the
4,800 training judgements. The \emph{raw} policy used in
\cref{sec:ablations} keeps every pair and trains on the share of verdicts that say yes as a soft target.

\paragraph{Training and validation.}
Train (807 events) and validation (109 events, 643 judgements, 216 positives) are event-disjoint
(\cref{tab:data}). Validation labels follow the cleaned policy. For 41\% of validation judgements the only
verdict came from a JSON answer, and where focused and JSON verdicts disagree the focused one is gold, so a
model answering in JSON is penalised exactly where its format's verdict was overruled. The generative
model's JSON prompt does not ask 28 of the validation judgements (mostly three rare questions), and one
validation event (4 judgements) has no multi-key JSON example for the same frames, so it cannot be posed to
the generative model in that form. Head-to-head comparisons on validation therefore use the 611 judgements
both models answer (108 events, 211 positives). Model variants and thresholds were selected on this set. \gen{}'s
LoRA merge weight was also chosen by accuracy on its own validation rows, which come from the same validation
events; its checkpoint is the last one, which also had the lowest validation loss.

\paragraph{Held-out events.}
The 120 held-out events of the golden set share no event or source clip with training or validation, and
we scored them only after all models and thresholds were fixed; 28 of them come from cameras absent from
training. Each event has 4 or 5
questions, 515 judgements in all, 241 positive. Each judgement has a single label, so the held-out gold
has none of the format asymmetry above. Events carry 2--12 frames (median 10). The questions
use 37 free-form wordings, none identical to a checklist question (for example \emph{``Is the person
standing on the box?''}), and only one of which occurs anywhere in the generative model's training data.
The set therefore tests new events and new phrasing at once. For analysis we group the wordings into concepts (\cref{tab:heldout_groups}); macro averages run
over the ten concepts with at least 5 positives and 5 negatives. We also map the wordings that correspond
to a trained checklist question onto it (\cref{sec:heldout}).

\begin{table}[t]
\centering
\small
\caption{Training and validation data: positives / judgements per checklist question. Macro balanced
accuracy averages the \emph{quotable} questions, those with at least 5 positives and 5 negatives in the set
being scored: on all 643 validation judgements, the eleven named questions except \q{truck_open}$^\dagger$ (ten); on the
611 judgements both models answer (\cref{tab:main}), \q{cargo_thrown} has 4 positives and drops out, leaving
nine. Rare questions have fewer than 5 validation positives. $^\dagger$Not quotable: 3 validation negatives.}
\label{tab:data}
\setlength{\tabcolsep}{6pt}
\begin{tabular}{@{}lrr@{}}
\toprule
Question & Train & Validation \\
\midrule
\q{person_on_cargo}          & 361/580 & 49/78  \\
\q{loading_or_unloading}     & 348/455 & 43/59  \\
\q{truck_open}$^\dagger$     & 175/224 & 26/29  \\
\q{person_climbing}          & 138/448 & 22/60  \\
\q{ppe_compliant}            & 108/267 & 12/36  \\
\q{equipment_in_use}         &  96/155 & 15/21  \\
\q{cargo_thrown_or_dragged}  &  83/227 &  9/29  \\
\q{workers_idle}             &  72/799 &  8/107 \\
\q{pallet_jack_in_use}       &  48/455 &  7/61  \\
\q{cargo_thrown}             &  38/257 &  5/35  \\
\q{unloading}                &  26/149 &  6/21  \\
\midrule
9 rare questions   &  75/784 & 14/107 \\
\midrule
Total (807 / 109 events)     & 1,568/4,800 & 216/643 \\
\bottomrule
\end{tabular}
\end{table}

\begin{table}[t]
\centering
\small
\caption{Held-out events of the golden set (120 events, 515 judgements): the 37 free-form wordings grouped by concept.
PPE = personal protective equipment. ``Other'' pools unrelated wordings and counts as one concept in macro
averages. $^\ast$Not quotable (fewer than 5 positives).}
\label{tab:heldout_groups}
\setlength{\tabcolsep}{4pt}
\resizebox{\columnwidth}{!}{%
\begin{tabular}{@{}llr@{}}
\toprule
Concept & Example wording & Pos/Neg \\
\midrule
On cargo or a raised surface & Is the person standing on the box? & 73/98 \\
Wearing a vest             & Is the person wearing a PPE vest? & 44/53 \\
Wearing a helmet           & Is the person wearing a PPE helmet? & 30/46 \\
Box thrown                 & Is the box being thrown? & 23/18 \\
Standing on the floor      & Is any person standing on the floor? & 21/5 \\
Workers idle               & Is the person idle? & 14/14 \\
Pallet jack in use         & Is a pallet jack being used? & 14/7 \\
Forklift present           & Is there a forklift present? & 8/12 \\
Loading or unloading       & Is there loading or unloading happening? & 5/7 \\
Other (phone, welding, \ldots) & Is the person using mobile phone? & 5/9 \\
PPE violation$^\ast$       & Is there any worker who is not wearing a vest or helmet? & 4/5 \\
\midrule
Total & 37 wordings & 241/274 \\
\bottomrule
\end{tabular}}
\end{table}

%% file: sections/method.tex
\section{Method}
\label{sec:method}

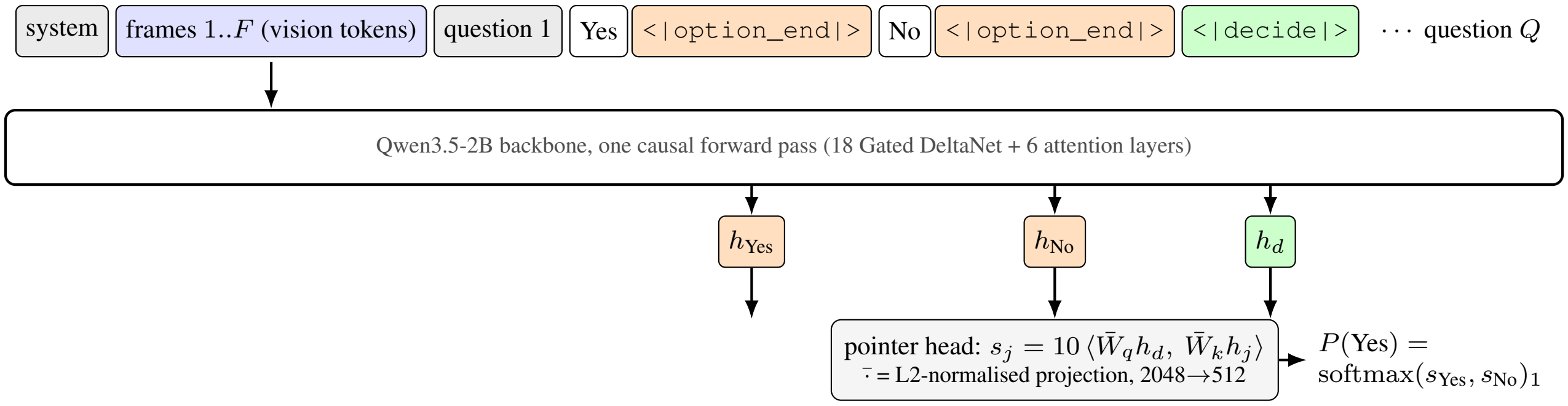
\begin{figure*}[t]
\centering
\begin{tikzpicture}[
  font=\footnotesize,
  tok/.style={draw, rounded corners=2pt, minimum height=0.55cm, inner sep=3pt, fill=#1},
  tok/.default=white,
  lbl/.style={font=\scriptsize, text=black!70},
  arr/.style={-{Latex[length=2mm]}, thick},
]
\node[tok=black!8] (sys) {system};
\node[tok=blue!12, right=2pt of sys] (img) {frames $1..F$ (vision tokens)};
\node[tok=black!8, right=2pt of img] (q1) {question 1};
\node[tok=white, right=2pt of q1] (y1) {Yes};
\node[tok=orange!25, right=1pt of y1] (oe1) {\optend};
\node[tok=white, right=2pt of oe1] (n1) {No};
\node[tok=orange!25, right=1pt of n1] (oe2) {\optend};
\node[tok=green!20, right=2pt of oe2] (d1) {\decide};
\node[right=3pt of d1] (dots) {$\cdots$ question $Q$};

\node[draw, thick, rounded corners=3pt, fit=(sys)(dots), inner sep=3pt, yshift=-1.25cm, minimum height=0.8cm,
      label={[lbl]center:Qwen3.5-2B backbone, one causal forward pass (18 Gated DeltaNet + 6 attention layers)}] (bb) {};
\draw[arr] ($(img.south)+(0,-0.05)$) -- ($(img.south |- bb.north)$);

\coordinate (k1) at ($(oe1.south |- bb.south)+(0,-0.6)$);
\coordinate (k2) at ($(oe2.south |- bb.south)+(0,-0.6)$);
\coordinate (qd) at ($(d1.south |- bb.south)+(0,-0.6)$);
\node[tok=orange!25] (h1) at (k1) {$h_{\text{Yes}}$};
\node[tok=orange!25] (h2) at (k2) {$h_{\text{No}}$};
\node[tok=green!20] (hd) at (qd) {$h_{d}$};
\draw[arr] (bb.south -| h1) -- (h1);
\draw[arr] (bb.south -| h2) -- (h2);
\draw[arr] (bb.south -| hd) -- (hd);

\node[draw, rounded corners=3pt, fill=black!4, below=0.55cm of h2, align=center, inner sep=4pt] (head)
  {pointer head: $s_j = 10\,\langle \bar W_q h_d,\ \bar W_k h_j\rangle$\\[-1pt]{\scriptsize $\bar{\cdot}$ = L2-normalised projection, 2048$\to$512}};
\draw[arr] (h1) -- (h1 |- head.north);
\draw[arr] (h2) -- (head);
\draw[arr] (hd) -- (hd |- head.north);
\node[right=0.3cm of head, align=left] (p) {$P(\text{Yes}) =$\\$\mathrm{softmax}(s_{\text{Yes}}, s_{\text{No}})_1$};
\draw[arr] (head) -- (p);
\end{tikzpicture}
\caption{The decision model reads the frames and every question in one forward pass. Each question lists
its two options, each followed by an \optend{} marker, and ends with a \decide{} marker. A pointer head
scores each option's marker state against the question's \decide{} state; a softmax over the two scores
gives $P(\text{Yes})$. No text is generated.}
\label{fig:arch}
\end{figure*}

\subsection{Decision model}

We call our decision model \ours{}; this section describes its input, head, training and serving.

\paragraph{Sequence.}
Following VideoJev~\citep{zhu2026videojev}, we encode an event as one chat sequence (\cref{fig:arch}): a
system prompt, one user turn holding the event's frames (each preceded by a frame label), then one user
turn per question of the form
\begin{center}\small \emph{question}\ \texttt{Options:}\ \texttt{Yes}\optend\ \texttt{No}\optend\ \decide\end{center}
No answers appear in the sequence. The two markers are new tokens whose
embeddings are initialised from the end-of-turn token and learned.

\paragraph{Pointer head.}
Let $h_d$ be the hidden state at a question's \decide{} marker and $h_j$ the state at the \optend{}
marker of option $j\in\{\text{Yes},\text{No}\}$. The head computes
\begin{equation}
  s_j = \tau\, \frac{W_q h_d}{\lVert W_q h_d\rVert}^{\!\top} \frac{W_k h_j}{\lVert W_k h_j\rVert},
  \qquad P(j) = \frac{e^{s_j}}{\sum_{j'} e^{s_{j'}}},
\end{equation}
with $W_q, W_k \in \mathbb{R}^{512\times 2048}$, and $\tau=10$ (2.1M parameters).
Hidden states are read after the attention block of the last layer, without its MLP.
Because options are tokens in the input rather than rows of a weight matrix, the same head serves any
question and any option set.

\paragraph{Joint questions on a hybrid backbone.}
All questions of an event share one pass, so later questions attend to the text of earlier ones (never
to their answers). On attention-only backbones a block mask can isolate questions; on Qwen3.5, 18 of the
24 layers are Gated DeltaNet~\citep{yang2025gateddeltanet} layers with a recurrent state that ignores
attention masks. We therefore accept the cross-question context, shuffle question order and option order
every epoch during training, fix a sorted order at inference, and measure the effect in \cref{sec:order}.

\paragraph{Training.}
The backbone is Qwen3.5-2B~\citep{qwen35} with its vision tower frozen. We train LoRA adapters~\citep{hu2022lora}
on the attention, MLP and Gated DeltaNet projections of every language-model layer, jointly with the head and marker embeddings. The loss is cross-entropy on the
correct option of every question in the batch. \Cref{tab:hparams} lists the training settings of both models.

\paragraph{Serving.}
We serve the model with vLLM~\citep{kwon2023vllm} as a pooling model through an out-of-tree plugin, with
no change to the engine. The plugin subclasses vLLM's Qwen3.5 model and adds a pooler that runs the
pointer head at the marker positions and returns one probability per question. To export, we merge the
LoRA weights, write the learned marker embeddings into the embedding table, and zero the last layer's MLP
output projection, which is equivalent to reading after its attention block. Weights are quantized to
FP8 (dynamic per-token activations) with LLM Compressor, keeping the zeroed MLP in bf16. Served
probabilities match the training-code implementation to within 0.015.

\subsection{Generative baseline}
\label{sec:baseline}
The baseline, \gen, is the same base model fine-tuned with LoRA, also on the Gated
DeltaNet projections, with next-token loss on answer tokens and the same LoRA configuration (\cref{tab:hparams}). Its training corpus is broader
than the decision model's: 10,422 examples covering scene descriptions, multi-key JSON answers, counting,
bounding boxes and focused yes/no questions. About four fifths of them are built from the same training
events; the remaining fifth come from public image datasets. Unless noted it is served
with the standard multi-key JSON prompt, which asks for a short scene description followed by one boolean
per question, and JSON-schema-constrained decoding, and its verdict for a
question is the generated boolean. FP8 weights are produced with the same recipe.

\gen{} can be asked in two ways, both seen in its training data: with one multi-key JSON prompt that
lists every question of the event, or with one focused prompt per question that it answers with
\texttt{Yes} or \texttt{No}. To give \gen{} a score rather than a hard verdict, we read the top-20 token
log-probabilities at the position where each answer starts and set $P(\text{yes}) = p(\text{yes}) /
(p(\text{yes}) + p(\text{no}))$ over the \texttt{true}/\texttt{false} or \texttt{Yes}/\texttt{No}
tokens, without changing the generated text. Both models can then be thresholded and compared at
matched false alarms.

\begin{table}[t]
\centering
\small
\caption{Training settings. Both models use the same backbone, LoRA configuration and learning rate, with the
vision tower frozen. A \ours{} batch is 16 events, each with all its questions; a \gen{} batch is 16
prompt--answer rows. \ours{} reads the last layer before its MLP, so that MLP has no adapter.}
\label{tab:hparams}
\setlength{\tabcolsep}{4pt}
\resizebox{\columnwidth}{!}{%
\begin{tabular}{@{}lll@{}}
\toprule
& \ours{} & \gen{} \\
\midrule
LoRA rank / $\alpha$ / dropout & 16 / 16 / 0.05 & 16 / 16 / 0.05 \\
LoRA targets & \multicolumn{2}{l}{attention, Gated DeltaNet and MLP projections, all LM layers} \\
Loss & cross-entropy over options & next-token, answer tokens \\
Optimizer & AdamW & AdamW (8-bit) \\
Learning rate & $1\times10^{-4}$ (LoRA and head) & $1\times10^{-4}$ \\
Schedule & cosine, 5\% linear warm-up & cosine, 3\% warm-up \\
Weight decay & 0 (LoRA), 0.01 (head, markers) & 0.01 \\
Batch & 16 events & 16 rows (8 $\times$ 2 accumulated) \\
Epochs / optimizer steps & 2 / 102 & 2 / 1,304 \\
Precision & bf16 & bf16 \\
Seeds & 3407, 1, 2 & 3407 \\
\bottomrule
\end{tabular}}
\end{table}

%% file: sections/setup.tex
\section{Experimental setup}
\label{sec:setup}

\paragraph{Metrics.}
Because positives are rare, raw accuracy is uninformative (majority baselines exceed 90\% on several
questions). We report, per question, balanced accuracy $\tfrac12(\text{TPR}+\text{TNR})$, the mean of the true-positive
and true-negative rates, and its macro
average over \emph{quotable} questions (at least 5 positives and 5 negatives in the set being scored: nine
questions on the 611 shared validation judgements, ten on all 643, ten concepts on held-out Test~1, and all
six and five mapped questions on Tests~2 and~3); pooled recall over all
positives; and the number of positives caught when a model's threshold is set so that its total false
alarms (FA) equal a fixed budget. The last is the comparison an operator cares about, and it does not depend on
where each model happens to put its default threshold. For scores we report pooled area under the ROC curve (AUROC), macro AUROC over
quotable questions, and expected calibration error (ECE, 10 equal-width bins). Default thresholds are 0.5
for the decision model and the generated verdict for \gen{}.

\paragraph{Statistics.}
Judgements within an event are correlated, so all intervals are 95\% paired bootstrap intervals over
events (2,000 resamples), scoring both models on the same resampled events. Flip rates use Wilson
intervals. Matched-false-alarm thresholds are chosen on the evaluated judgements themselves, and tied scores are
thresholded together: this compares each model's ranking at a fixed false-alarm count, but does not predict
how many false alarms a fixed threshold would give on new data.

\paragraph{Held-out protocol.}
Each model receives the held-out questions in its own trained form. \gen{} and the untuned base model get
the held-out wording inside the focused-prompt template \gen{} was trained on (\emph{``Across all the
frames shown, in order: \ldots{} Answer Yes if this happens at any point in the sequence, otherwise
No.''}); \ours{} gets the bare question with its two options, all of an event's questions in one pass. We
run three held-out comparisons. \emph{Test~1} asks all 515 judgements as written. \emph{Test~2} maps the
wordings that correspond to six trained checklist questions onto those questions and asks every model the
trained wording (205 judgements; a key is positive if any mapped held-out answer for the event is). Test~2's
gold is approximate by construction. All six come from concepts of \cref{tab:heldout_groups}: on cargo or a raised
surface (\q{person_on_cargo}), box thrown (\q{cargo_thrown}), workers idle (\q{workers_idle}), pallet jack in
use (\q{pallet_jack_in_use}), and loading or unloading (\q{loading_or_unloading}); the sixth maps another
concept of \cref{tab:heldout_groups} onto a rare checklist question. \emph{Test~3} reproduces \gen{}'s multi-key setting: \gen{} receives the
exact eight-question multi-key JSON prompt from its training data, with JSON-schema-constrained decoding,
and \ours{} receives the same eight questions. Five of the eight map onto held-out judgements: the five Test~2 questions named above (185
judgements). No threshold is tuned on held-out data: we report 0.5,
and for \ours{} also a rule fixed during training: the positive rate of each question in the training
data, smoothed as $(p+1)/(N+2)$ for $p$ positives among $N$ training judgements and clipped to
$[0.02, 0.98]$.

\paragraph{Seeds.}
The decision model is trained with three seeds (3407, 1, 2), each exported and quantized the same way, and
held-out results report their mean $\pm$ standard deviation. \gen{} is a single run, so no interval in this paper includes its seed-to-seed variation.

\paragraph{Serving.}
Both models are served in FP8 by vLLM 0.32 with identical server settings: 8,192-token context, at most 64
concurrent sequences, prefix caching off, up to 15 images per request at the $640\times640$ resize. The
validation head-to-head and its speed benchmark ran on one NVIDIA L40S (48\,GB); the held-out evaluation,
the held-out speed benchmark and the ablations ran on one NVIDIA RTX PRO 5000 (48\,GB). On held-out events,
\ours{} (seed 3407) is the FP8 build from the L40S run and \gen{} is the second FP8 build used in the
ablations (\cref{sec:ablations}); the decision model's two builds agree on validation (162 caught at 24 false
alarms; AUROC 0.938 vs 0.937). For speed, every
event is sent once at each concurrency level (1, 8, 16, 32, 64) after a warm-up; we report completed events
per second and the median single-request latency at concurrency 1. The untuned base model is served in
bf16.

\paragraph{Ablation runs.}
Ablations (\cref{sec:ablations}) are on the validation set. Trained variants use the decision model's exact
recipe and are scored with the training-code evaluator (bf16, each question scored with both option orders
and averaged) on all 643 validation judgements, against a decision model retrained in the same run.

%% file: sections/results.tex
\section{Results}
\label{sec:results}

\subsection{Validation}
\label{sec:validation}

\begin{table*}[t]
\centering
\small
\caption{Validation: decision model vs generative fine-tune with the multi-key JSON prompt, both FP8, same
GPU (L40S) and engine (vLLM 0.32), on the 611 validation judgements both answer (108 events, 211 positives,
400 negatives). Model variants and thresholds were selected on this set. Deltas are paired bootstrap 95\%
intervals over events. For \gen{}, caught @ 24 FA is its generated verdicts, which give 24 false alarms; these
carry no score, so no ECE. Scoring a second FP8 build of \gen{} gives 136 at 24 FA and ECE 0.12
(\cref{sec:ablations}). In the $\Delta$ row, macro BA and recall compare \ours{} at threshold 0.5, and caught @ 24 FA compares it at
threshold 0.64. Latency: one request at a time (concurrency 1).}
\label{tab:main}
\setlength{\tabcolsep}{5pt}
\resizebox{\textwidth}{!}{%
\begin{tabular}{@{}lccccccc@{}}
\toprule
& \multicolumn{4}{c}{Accuracy} & Calibration & \multicolumn{2}{c}{Speed} \\
\cmidrule(lr){2-5}\cmidrule(lr){6-6}\cmidrule(lr){7-8}
Model & Macro BA & Recall & False alarms & Caught @ 24 FA & ECE & Events/s (peak) & Latency \\
\midrule
\gen{} (JSON, generated booleans) & 70.0 & 62.6 & 24 & 132 & -- & 11.3 & 0.583\,s \\
\ours{} (threshold 0.5)  & \textbf{76.8} & \textbf{81.0} & 35 & -- & \textbf{0.03} & \textbf{15.6} & \textbf{0.156\,s} \\
\ours{} (threshold 0.64) & -- & 76.8 & 24 & \textbf{162} & -- & -- & -- \\
\midrule
$\Delta$ vs \gen{} & +6.8 [+2.4, +12.4] & +18.5 [+12.8, +23.8] & & +30 & & 1.4$\times$ & 3.7$\times$ \\
\bottomrule
\end{tabular}}
\end{table*}

\Cref{tab:main} gives the validation comparison against \gen{} with its multi-key JSON prompt. At its
default threshold the decision model has 6.8 points higher macro balanced accuracy and 18.5 points higher
recall, at the cost of 11 more false alarms (35 vs 24 of 400 negatives). At a threshold of 0.64 it raises
exactly \gen{}'s 24 false alarms and still catches 162 of 211 positives, against 132. When \gen{} is also
given a score (\cref{sec:baseline}; both models' second FP8 builds, scored together in a separate run,
\cref{sec:ablations}), the decision model still ranks better: AUROC 0.937 vs 0.905 ($+3.2$
[$+1.3$, $+5.1$]), with 162 vs 136 caught at 24 false alarms (\cref{sec:ablations}). Its validation
probabilities are calibrated (ECE 0.03, against 0.12 for \gen{}'s scores).

\paragraph{Baseline prompt format.}
\label{sec:prompt}
Part of this advantage depends on how \gen{} is asked. With its verdicts pooled over every prompt form it
was trained on (focused questions and JSON; one majority vote per judgement, bf16, all 643 judgements),
\gen{} reaches 73.8 macro BA
and 69.4 recall with 30 false alarms, against 74.7 and 79.2 with 34 for the decision model: a
balanced-accuracy difference of $+0.8$ [$-4.3$, $+5.6$], within noise, but a recall difference of $+9.7$
[$+3.9$, $+15.5$]. The balanced-accuracy gain in \cref{tab:main} thus depends on asking \gen{} with the JSON
prompt alone, partly through the gold asymmetry described in \cref{sec:data}.

\paragraph{Per question.}
\Cref{tab:perq} breaks the validation result down. Most of the gain comes from two people-safety questions,
\q{person_on_cargo} (48 vs 27 of 49 caught) and \q{person_climbing} (15 vs 6 of 22). The decision model pays
for its recall mainly on \q{person_on_cargo}, with 10 false alarms against 3. Both models are weak on the
same questions (\q{ppe_compliant}, \q{unloading}, \q{pallet_jack_in_use}), which points to data rather than
the readout.

\begin{table}[t]
\centering
\small
\caption{Validation, per question, on the 611 shared judgements; \ours{} at threshold 0.5, \gen{} with the
JSON prompt. BW = \gen{}, BD = \ours{}. Pos/Neg = gold positives/negatives. $^\ddagger$\q{cargo_thrown} (4 positives here) and five rare
questions. Of the other four rare questions, the JSON prompt does not ask three, and one has no judgement
among these events.}
\label{tab:perq}
\setlength{\tabcolsep}{3pt}
\resizebox{\columnwidth}{!}{%
\begin{tabular}{@{}lrrrrr@{}}
\toprule
& & \multicolumn{2}{c}{Caught} & \multicolumn{2}{c}{False alarms} \\
\cmidrule(lr){3-4}\cmidrule(l){5-6}
Question & Pos/Neg & BW & BD & BW & BD \\
\midrule
\q{person_on_cargo}         & 49/29 & 27 & \textbf{48} & \textbf{3} & 10 \\
\q{loading_or_unloading}    & 43/16 & 42 & \textbf{43} & 10 & \textbf{8} \\
\q{truck_open}              & 26/3  & 26 & 26 & 1 & 1 \\
\q{person_climbing}         & 22/38 & 6  & \textbf{15} & 5 & \textbf{4} \\
\q{equipment_in_use}        & 15/6  & 11 & \textbf{12} & 0 & 0 \\
\q{ppe_compliant}           & 12/23 & 5  & 5  & 2 & 2 \\
\q{cargo_thrown_or_dragged} & 9/20  & 6  & \textbf{7}  & 0 & 0 \\
\q{workers_idle}            & 8/98  & 3  & \textbf{4}  & \textbf{1} & 3 \\
\q{pallet_jack_in_use}      & 7/54  & 4  & 4  & 0 & 0 \\
\q{unloading}               & 6/15  & 0  & \textbf{1}  & 0 & 0 \\
\q{cargo_thrown} + 5 rare$^\ddagger$ & 14/98 & 2  & \textbf{6}  & \textbf{2} & 7 \\
\midrule
All                         & 211/400 & 132 & \textbf{171} & \textbf{24} & 35 \\
\bottomrule
\end{tabular}}
\end{table}

\subsection{Held-out events}
\label{sec:heldout}

\begin{table*}[t]
\centering
\small
\caption{Held-out events of the golden set (120 events). \ours{}: mean {\scriptsize$\pm$} standard deviation over three training seeds,
threshold 0.5. \gen{} and the untuned base model: one run. Test~1: all judgements, held-out wording; Test~2:
wordings mapped onto six trained checklist questions, trained wording; Test~3: \gen{} with its
multi-key JSON prompt and \ours{} with the same eight questions, scored on the five that map. Caught @ $k$
FA = positives caught when the threshold allows $k$ false alarms. No entry is marked as best: per-seed paired
intervals for the key differences are given in the text.}
\label{tab:heldout}
\setlength{\tabcolsep}{4.5pt}
\resizebox{\textwidth}{!}{%
\begin{tabular}{@{}llccccccc@{}}
\toprule
& Model & Macro BA & Recall & False alarms & AUROC & Macro AUROC & ECE & Caught @ 15 / 24 FA \\
\midrule
\multirow{3}{*}{\shortstack[l]{Test 1: as written\\{\footnotesize 515 judgements, 241 pos.}}}
 & \ours{}        & \pmsd{72.6}{0.7} & \pmsd{68.3}{6.3} & \pmsd{55.3}{9.3} & \pmsd{0.827}{0.005} & \pmsd{0.807}{0.004} & \pmsd{0.097}{0.014} & \pmsd{93}{5} / \pmsd{112}{10} \\
 & \gen{} (focused) & 73.3 & 75.1 & 69 & 0.819 & 0.811 & 0.101 & 78 / 98 \\
 & Untuned 2B     & 71.7 & 85.1 & 105 & 0.798 & 0.775 & 0.128 & 66 / 83 \\
\midrule
\multirow{3}{*}{\shortstack[l]{Test 2: checklist wording\\{\footnotesize 205 judgements, 126 pos.}}}
 & \ours{}        & \pmsd{72.1}{1.5} & \pmsd{69.3}{2.4} & \pmsd{16.3}{1.5} & \pmsd{0.810}{0.008} & \pmsd{0.846}{0.019} & \pmsd{0.159}{0.017} & \pmsd{85}{2} / \pmsd{99}{3} \\
 & \gen{} (focused) & 69.1 & 77.8 & 27 & 0.807 & 0.817 & 0.169 & 89 / 96 \\
 & Untuned 2B     & 68.7 & 83.3 & 34 & 0.802 & 0.798 & 0.164 & 84 / 96 \\
\midrule
\multirow{2}{*}{\shortstack[l]{Test 3: multi-key JSON\\{\footnotesize 185 judgements, 118 pos.}}}
 & \ours{}        & \pmsd{68.0}{1.4} & \pmsd{69.5}{0.8} & \pmsd{16.3}{2.3} & \pmsd{0.793}{0.010} & \pmsd{0.815}{0.021} & \pmsd{0.156}{0.011} & \pmsd{82}{2} / \pmsd{95}{3} \\
 & \gen{} (JSON)  & 71.3 & 59.3 & 5 & 0.818 & 0.817 & 0.240 & 85 / 93 \\
\bottomrule
\end{tabular}}
\end{table*}

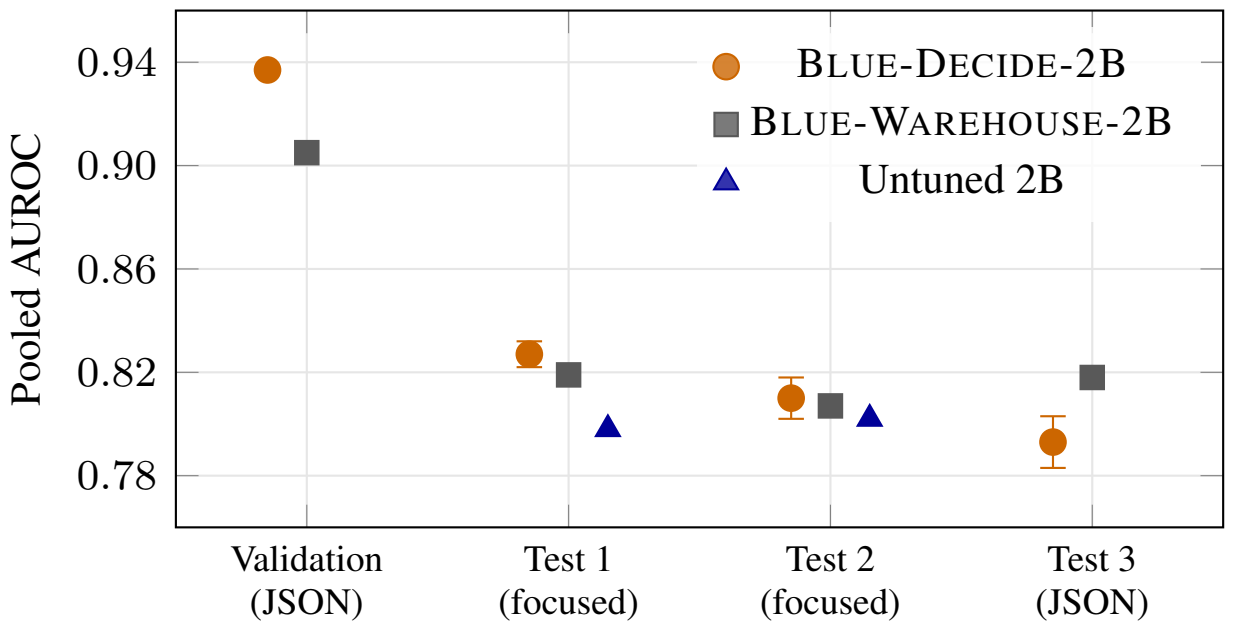
\begin{figure}[t]
\centering
\begin{tikzpicture}
\begin{axis}[
  width=\columnwidth, height=5.0cm,
  ymin=0.76, ymax=0.96, xmin=0.5, xmax=4.5,
  xtick={1,2,3,4}, xticklabels={{Validation\\(JSON)},{Test 1\\(focused)},{Test 2\\(focused)},{Test 3\\(JSON)}},
  xticklabel style={align=center, font=\scriptsize},
  ylabel={Pooled AUROC}, ytick={0.78,0.82,0.86,0.90,0.94},
  yticklabel style={/pgf/number format/fixed, /pgf/number format/fixed zerofill, /pgf/number format/precision=2, font=\footnotesize},
  label style={font=\footnotesize}, grid=major, grid style={black!10},
  legend style={at={(0.98,0.97)}, anchor=north east, font=\footnotesize, draw=none, fill=white, fill opacity=0.8, text opacity=1},
]
\addplot[only marks, mark=*, mark size=2.4pt, color=orange!80!black, error bars/.cd, y dir=both, y explicit]
  coordinates {(0.85,0.937) (1.85,0.827) +- (0,0.005) (2.85,0.810) +- (0,0.008) (3.85,0.793) +- (0,0.010)};
\addlegendentry{\ours{}}
\addplot[only marks, mark=square*, mark size=2.2pt, color=black!65] coordinates {(1,0.905) (2,0.819) (3,0.807) (4,0.818)};
\addlegendentry{\gen{}}
\addplot[only marks, mark=triangle*, mark size=2.6pt, color=blue!60!black] coordinates {(2.15,0.798) (3.15,0.802)};
\addlegendentry{Untuned 2B}
\end{axis}
\end{tikzpicture}
\caption{Ranking quality on validation and on the three held-out tests. On validation (611 judgements,
\gen{} scored from its JSON log-probabilities) the decision model is ahead; on held-out events the gap
closes or reverses. Validation values are from \cref{sec:ablations}, held-out values from
\cref{tab:heldout}. Error bars: standard deviation over three \ours{} seeds (held-out only). Paired 95\%
intervals for the AUROC difference are about $\pm$2 points on validation and Test~1, $\pm$2.5 on Test~2 and $\pm$6
on Test~3 (per seed; together the three Test~3 intervals span $-9$ to $+5$). The untuned model was
not run on validation or Test~3.}
\label{fig:gap}
\end{figure}

\paragraph{No detectable ranking difference.}
\Cref{tab:heldout} gives the held-out results and \cref{fig:gap} sets them next to validation. On held-out
events we detect no difference in how the two fine-tuned models rank events. With the questions as written, \ours{} reaches
AUROC 0.827$\pm$0.005 against 0.819 for \gen{}; every seed is ahead, but no seed's paired interval excludes
zero ($+0.2$ [$-1.6$, $+2.0$], $+1.1$ [$-0.9$, $+3.2$], $+1.1$ [$-0.7$, $+2.8$]). With the trained checklist
wording the two are within one point (0.810 vs 0.807). Against the multi-key JSON prompt, \gen{} ranks
slightly better (0.818 vs 0.793$\pm$0.010), again within every seed's interval. The cleanest like-for-like
case is the JSON comparison, which uses the same \gen{} build and the same scoring as the validation
ablation: there the decision model led by 3.2 AUROC points on validation and trails by 2.5 on held-out
events, with per-seed intervals of about $\pm$6 points that together span $-9$ to $+5$. These intervals rule out large differences on
Test~1 but not on Test~3. On Test~1 both fine-tuned models are also only 2--4 AUROC points above the
untuned 2B base model (pooled 0.798, macro 0.775).

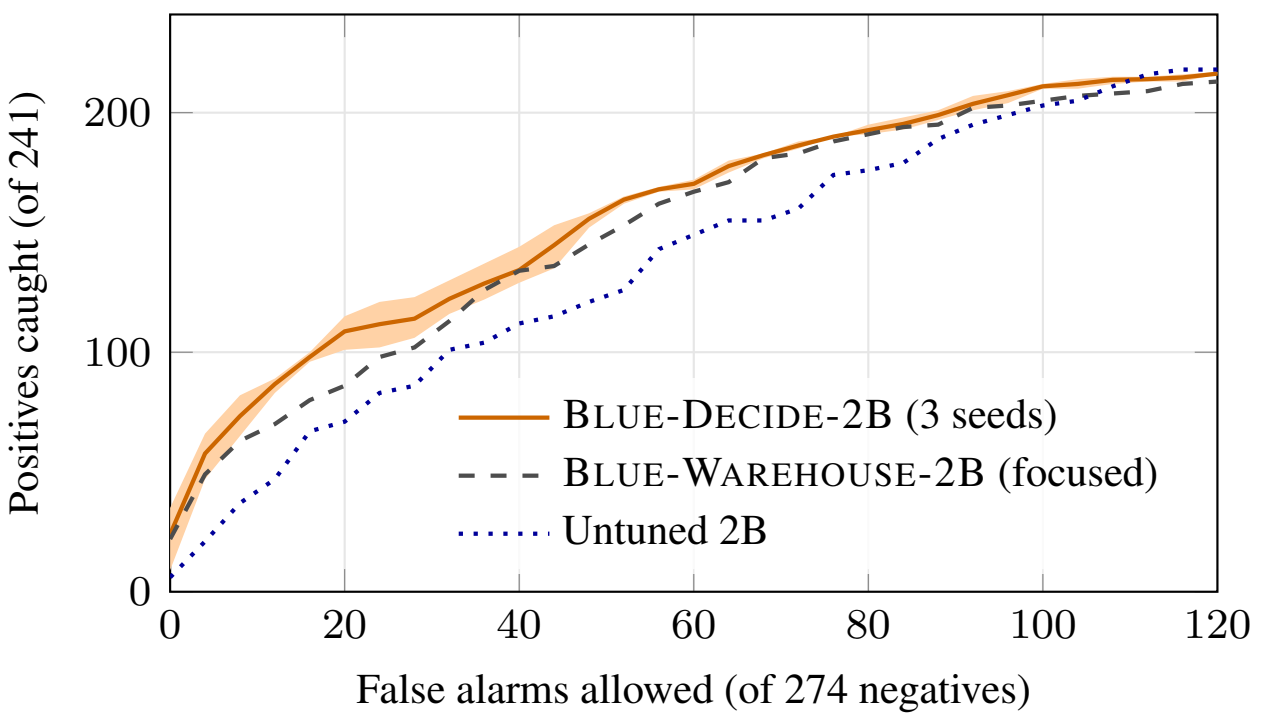
\begin{figure}[t]
\centering
\begin{tikzpicture}
\begin{axis}[
  width=\columnwidth, height=5.4cm,
  xmin=0, xmax=120, ymin=0, ymax=241,
  xlabel={False alarms allowed (of 274 negatives)}, ylabel={Positives caught (of 241)},
  grid=major, grid style={black!10},
  legend pos=south east, legend cell align=left, legend style={font=\footnotesize, draw=none, fill=white, fill opacity=0.8, text opacity=1},
  tick label style={font=\footnotesize}, label style={font=\footnotesize},
]
\addplot[name path=dmax, draw=none, forget plot] coordinates {(0,35) (4,66) (8,82) (12,89) (16,100) (20,115) (24,121) (28,123) (32,130) (36,137) (40,144) (44,153) (48,158) (52,165) (56,169) (60,172) (64,180) (68,183) (72,188) (76,190) (80,195) (84,198) (88,201) (92,207) (96,209) (100,212) (104,214) (108,215) (112,215) (116,216) (120,217)};
\addplot[name path=dmin, draw=none, forget plot] coordinates {(0,9) (4,47) (8,65) (12,83) (16,96) (20,101) (24,102) (28,106) (32,116) (36,122) (40,129) (44,135) (48,152) (52,162) (56,167) (60,168) (64,175) (68,181) (72,185) (76,190) (80,191) (84,193) (88,197) (92,201) (96,204) (100,210) (104,210) (108,212) (112,213) (116,213) (120,216)};
\addplot[orange!35, forget plot] fill between[of=dmax and dmin];
\addplot[thick, color=orange!80!black] coordinates {(0,24.0) (4,57.7) (8,73.3) (12,86.7) (16,98.0) (20,108.7) (24,111.7) (28,114.0) (32,122.3) (36,128.7) (40,134.3) (44,144.7) (48,155.7) (52,163.7) (56,168.0) (60,170.3) (64,177.7) (68,182.3) (72,186.3) (76,190.0) (80,192.7) (84,195.3) (88,199.0) (92,203.7) (96,207.3) (100,211.0) (104,212.0) (108,213.7) (112,214.0) (116,214.7) (120,216.3)};
\addlegendentry{\ours{} (3 seeds)}
\addplot[thick, dashed, color=black!70] coordinates {(0,22) (4,49) (8,63) (12,70) (16,80) (20,86) (24,98) (28,102) (32,113) (36,126) (40,134) (44,136) (48,145) (52,153) (56,162) (60,167) (64,171) (68,181) (72,183) (76,188) (80,191) (84,194) (88,195) (92,202) (96,203) (100,205) (104,207) (108,208) (112,209) (116,212) (120,213)};
\addlegendentry{\gen{} (focused)}
\addplot[thick, dotted, color=blue!60!black] coordinates {(0,6) (4,21) (8,37) (12,47) (16,67) (20,71) (24,83) (28,86) (32,101) (36,104) (40,112) (44,115) (48,121) (52,126) (56,143) (60,149) (64,155) (68,155) (72,160) (76,174) (80,176) (84,179) (88,189) (92,195) (96,199) (100,203) (104,205) (108,211) (112,216) (116,218) (120,218)};
\addlegendentry{Untuned 2B}
\end{axis}
\end{tikzpicture}
\caption{Held-out Test~1 (515 judgements): positives caught as the threshold allows more false alarms.
\ours{}: mean of three seeds, band = min--max over seeds.}
\label{fig:curve}
\end{figure}

\paragraph{At equal false alarms.}
\Cref{fig:curve} plots positives caught against the false-alarm budget on Test~1. The mean over decision-model seeds
lies at or above \gen{}'s curve across the whole range: at 24 false alarms it catches 112$\pm$10 of 241
against 98 for \gen{} and 83 for the base model. The per-seed differences ($+4$, $+23$, $+14$) are
consistent in sign, but each interval includes zero ($+4$ [$-12$, $+30$], $+23$ [$-1$, $+47$], $+14$ [$-6$,
$+39$]). On Tests~2 and~3 the curves cross and the two models catch within three positives of each other at 24 false
alarms (99$\pm$3 vs 96; 95$\pm$3 vs 93).

\paragraph{The default operating points differ.}
At 0.5 the decision model is more cautious than focused \gen{}, and its recall varies across seeds (63.9 to
75.5 on Test~1; $-11.2$ to $+0.4$ points relative to \gen{}). Against the multi-key JSON prompt the
relationship reverses: JSON-prompted \gen{} raises only 5 false alarms and catches 59.3\% of positives,
and every decision-model seed has 9--11 more points of recall ($+11.0$ [$+1.9$, $+20.0$], $+10.2$
[$+0.9$, $+19.3$], $+9.3$ [$+0.8$, $+18.2$]) at 15--19 false alarms against 5. At \gen{}'s own 5 false
alarms, each seed catches 20--24 fewer positives than \gen{}. Neither default is better; they are different
operating points. Both models give a score that can be thresholded per question; the decision model's is
finer-grained and, on validation, better calibrated (\cref{sec:ablations}). Setting its threshold to each question's training positive rate, a rule fixed during training, raises
the decision model's Test~2 recall from 69.3 to 82.8 and its macro BA from 72.1 to 73.7 (means of three
seeds), at 25.7 false alarms; \gen{} reaches 77.8 recall and 69.1 macro BA at 27. Held-out
calibration is worse than on validation for every model (mean ECE 0.10--0.16 for \ours{}), though on
average no worse than \gen{}'s (0.10--0.24).

\paragraph{New wording and new cameras.}
\ours{} was trained on 20 fixed question wordings, while \gen{} saw many phrasings in its multi-format
corpus. On the 37 unseen wordings of Test~1 we nonetheless detect no ranking difference from \gen{}, so we see no sign
that training on 20 fixed wordings hurt transfer to new phrasing. On the 28 events from cameras absent from
training (116 judgements, 63 positives) AUROC is similar (0.84--0.85 for \ours{}, 0.87 for \gen{}, 0.84
for the base model), but at default thresholds both fine-tunes have lower macro BA than the untuned model
(74.9--76.6 for \ours{} and 66.9 for \gen{}, against 83.1). With three quotable concepts this split is
directional only.

\paragraph{Where both fail.}
The largest held-out errors are shared. Asked whether workers are idle (\emph{``Is the person idle?''}), both fine-tuned models
catch 1--2 of 14 idle events with no false alarms, while the untuned base model catches 13 (6 false
alarms). Our checklist defines idleness narrowly (\q{workers_idle}: \emph{no active handling or movement
happening}); the pattern is consistent with both fine-tunes having learned that narrower meaning while the
held-out labels use a broader one. \emph{``Is the box being thrown?''} is similar: 5--11 of 23 caught by
the fine-tuned models against 19 by the base model.

\subsection{Speed}
\label{sec:speed}

\begin{figure}[t]
\centering
\begin{tikzpicture}
\begin{groupplot}[
  group style={group size=2 by 1, horizontal sep=0.8cm},
  width=0.55\columnwidth, height=4.6cm,
  xmode=log, log basis x=2, xtick={1,8,16,32,64}, xticklabels={1,8,16,32,64},
  xlabel={Concurrent requests}, ymin=0, ymax=25, ytick={0,5,10,15,20}, grid=major, grid style={black!10},
  tick label style={font=\scriptsize}, label style={font=\footnotesize}, title style={font=\footnotesize},
]
\nextgroupplot[title={(a) Validation, L40S}, ylabel={Events per second}]
\addplot[thick, mark=*, color=orange!80!black] coordinates {(1,6.36) (8,15.52) (16,15.65) (32,15.53) (64,15.44)};
\addplot[thick, mark=square*, color=black!55] coordinates {(1,1.72) (8,6.92) (16,8.88) (32,10.37) (64,11.34)};
\nextgroupplot[title={(b) Held-out, RTX PRO 5000}, legend to name=thrlegend, legend columns=1, legend style={font=\scriptsize, draw=none, /tikz/every even column/.append style={column sep=1pt}}]
\addplot[thick, mark=*, color=orange!80!black] coordinates {(1,6.67) (8,14.75) (16,14.70) (32,14.58) (64,14.18)};
\addlegendentry{\ours{}}
\addplot[thick, mark=square*, color=black!55] coordinates {(1,1.66) (8,5.56) (16,6.60) (32,6.96) (64,6.55)};
\addlegendentry{\gen{} JSON}
\addplot[thick, mark=triangle*, color=blue!60!black] coordinates {(1,1.37) (8,3.90) (16,4.30) (32,3.72) (64,3.67)};
\addlegendentry{\gen{} per question}
\end{groupplot}
\end{tikzpicture}\\[2pt]
\ref{thrlegend}
\caption{Throughput in vLLM, FP8, one GPU; orange: \ours{}, grey: \gen{} JSON. (a) 108 validation events,
\gen{} with the JSON prompt. (b) 120 held-out events: \ours{} and \gen{} JSON answer the same eight questions per event; \gen{} per question
sends one request for each of the event's 4--5 held-out questions, repeating the image prefill (prefix
caching off); on those 4--5 questions \ours{} also peaks at 14.7 events per second. \gen{} JSON writes a
short description before its booleans.}
\label{fig:throughput}
\end{figure}
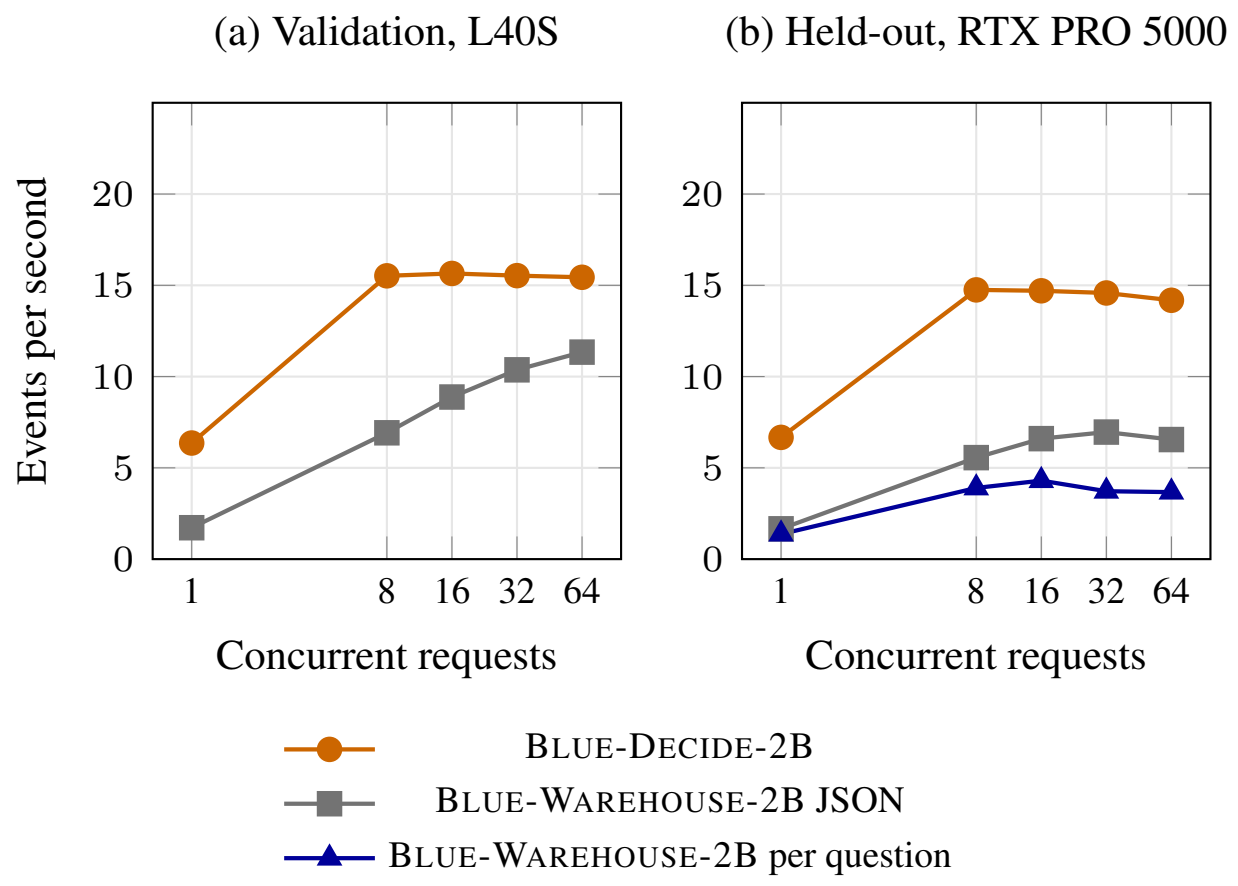

The decision model reads the input once and generates nothing; \gen{} reads the same input and then
decodes its answer, which with the JSON prompt includes a short scene description before the booleans
(about 100 generated tokens per event on validation). The comparison is therefore against \gen{} as
trained, not against a booleans-only output it never saw. On held-out events with the same eight questions, the decision model answers an event
in 0.166\,s against 0.592\,s for JSON-prompted \gen{} (median at concurrency 1, 3.6$\times$), and peaks at 14.7
against 7.0 events per second (2.1$\times$, \cref{fig:throughput}b). Asking \gen{} one focused question per
request, as in Tests~1 and~2, gives 4.3 events per second at peak against 14.7 for the decision model on
the same questions; with prefix caching disabled this repeats the image prefill for every question, so a
server that shares the image prefix across questions would narrow this gap. On validation, on the L40S, the corresponding numbers are 0.156 vs
0.583\,s (3.7$\times$) and 15.6 vs 11.3 events per second (1.4$\times$, \cref{fig:throughput}a); the
throughput ratio depends on the GPU and on how long \gen{}'s answers are, while the latency ratio is similar
on both GPUs. Throughput gains
are smaller than latency gains because about 85\% of an event's 2,000--3,000 input tokens are image tokens
that both models must process; the decision model saturates the GPU at 8 concurrent requests.

%% file: sections/ablations.tex
\section{Where did the validation advantage come from?}
\label{sec:ablations}

\begin{figure}[t]
\centering
\begin{tikzpicture}
\begin{axis}[
  xbar, bar shift=0pt, scale only axis, width=0.46\columnwidth, height=4.4cm, bar width=7pt,
  xmin=0, xmax=211, xlabel={Positives caught at 24 false alarms (of 211)},
  ytick={1,...,8}, y dir=reverse, ymin=0.4, ymax=8.6,
  yticklabels={\ours{} FP8, \ours{} bf16, \ours{} raw labels, \ours{} LM-head, Frozen 2B probe, \gen{} scored, SigLIP probe, DINOv2 probe},
  nodes near coords, nodes near coords style={font=\scriptsize},
  tick label style={font=\footnotesize}, label style={font=\footnotesize},
  axis x line*=bottom, axis y line*=left,
]
\addplot[fill=orange!60, draw=none] coordinates {(162,1) (159,2) (159,3) (156,4)};
\addplot[fill=black!35, draw=none] coordinates {(150,5) (136,6) (124,7) (104,8)};
\draw[dashed, black!60] (axis cs:136,0.5) -- (axis cs:136,6);
\end{axis}
\end{tikzpicture}
\caption{Positives caught when each model's threshold allows 24 false alarms, on the 611 shared
judgements. Orange: decision models; grey: the scored generative model and frozen probes; dashed line:
\gen{} scored (136). AUROC, top to bottom: 0.937, 0.938, 0.937, 0.931, 0.922, 0.905, 0.883, 0.859. The
\ours{} FP8 and \gen{} scored rows are vLLM FP8; the other rows use the bf16 training-code evaluator, and
\ours{} bf16 is the reference retrained in the same run as the variants.}
\label{fig:ablate}
\end{figure}
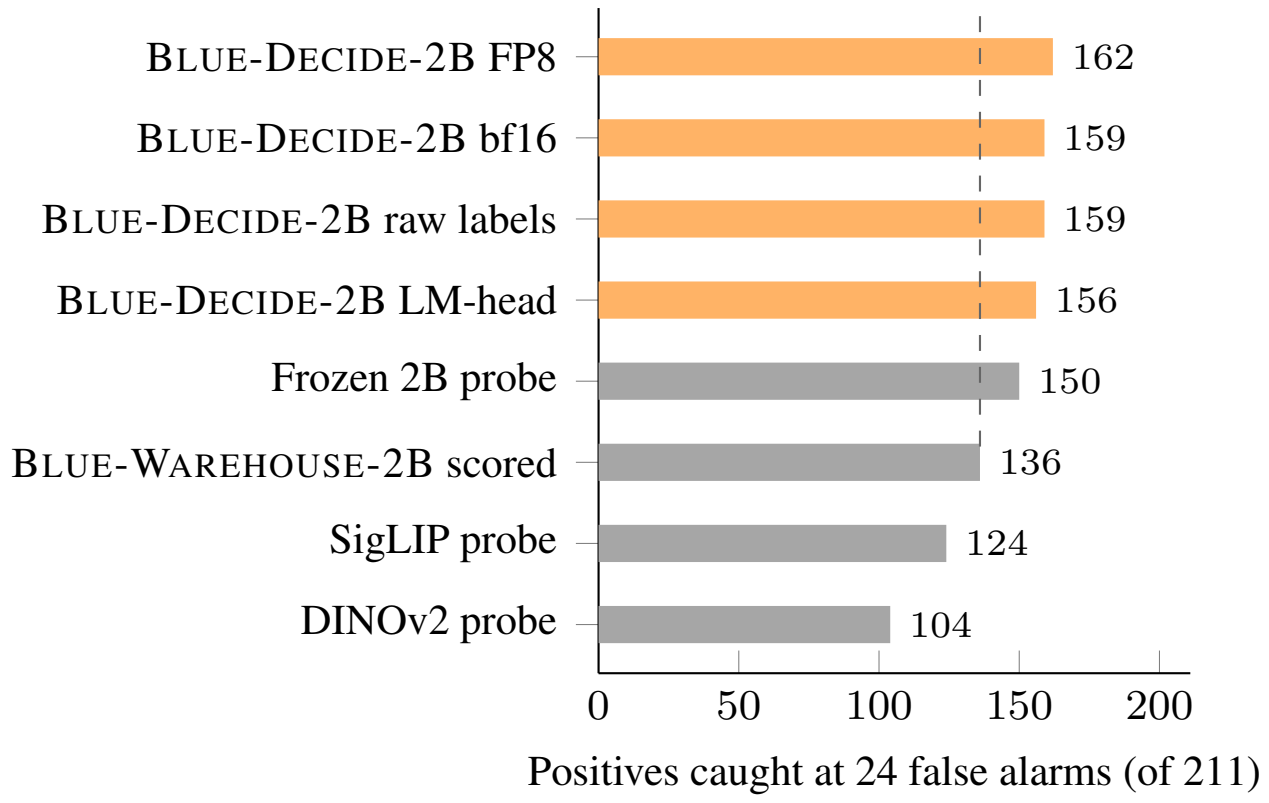

The validation comparison (\cref{sec:validation}) changes several things at once: the training objective (a
decision loss vs next-token loss on text), the readout (a pointer head vs a generated token), the labels
(cleaned vs raw), and the output path (a score vs a hard verdict). Following the concerns raised
in~\citep{yu2026visualjev,tang2026audit}, we separate them. All ablations in this section are on the
validation set; they explain the validation advantage, which the held-out set shows to be partly specific to
that set (\cref{sec:heldout}). \Cref{fig:ablate} summarises the result on the 611 shared judgements and
\cref{tab:ablate} gives the trained variants on all 643.

\paragraph{Was the generative model just at a bad operating point?}
We score \gen{} by the probability of its generated boolean (\cref{sec:baseline}) and compare at matched
false alarms. This run, on the RTX PRO 5000, used a second FP8 build of each model. Each pair of builds
used the same recipe and byte-identical bf16 weights but was quantized in a separately installed environment,
and the FP8 weights differ; we did not trace the cause. The decision model's second build also catches 162 at
24 false alarms, while \gen{}'s catches 139 with 29 false alarms from its own verdicts (vs 132 with 24 in
\cref{tab:main}), so we compare only within the run. At \gen{}'s own 29 false alarms the decision model catches 167 vs 139 ($+28$ [$+7$, $+46$]); with
\gen{}'s scores free to move, it catches 162 vs 136 at 24 false alarms and 129 vs 102 at 15, with pooled AUROC 0.937 vs 0.905 ($+3.2$ [$+1.3$, $+5.1$]) and macro AUROC 0.912 vs
0.859 ($+5.4$ [$+0.3$, $+10.3$]). The generative scores are also poorly calibrated (ECE 0.116 vs 0.028;
Brier 0.133 vs 0.091) and coarse, with 38\% of them within 0.001 of 0 or 1. On validation, part of the recall gap was
the operating point and most of the ranking gap was not; on held-out events the ranking gap is no longer detectable
(\cref{sec:heldout}).

\paragraph{Does the pointer head matter?}
We retrain with the same recipe but read the decision from the model's own \texttt{Yes}/\texttt{No}
token logits at the \decide{} marker, with no new head (the control of~\citep{yu2026visualjev}). This also
reads the full last layer instead of the attention block, because the language-model head expects it.
The two are not distinguishable at this sample size: on all 643 judgements, AUROC 0.930 vs 0.937 ($-0.7$ [$-1.5$,
$+0.2$]), macro BA 74.0 vs 73.6, and 156 vs 159 caught at 24 false alarms (the same counts on the 611). The head is a convenient readout, not the source of the gain.

\paragraph{Do cleaned labels matter?}
We retrain on the raw labels, keeping every conflicting verdict as a soft target. Ranking is unchanged
(all 643 judgements: AUROC 0.936 vs 0.937; 159 vs 159 caught at 24 false alarms) and so is macro BA (73.6 vs 73.6). The main
effect is on the default threshold: the raw-label model says yes less often (recall 74.5 vs
78.2, 26 vs 35 false alarms). Label cleaning does not explain the gain.

\paragraph{How much is already in the frozen backbone?}
A logistic-regression probe on the \decide{}-marker state of the untuned Qwen3.5-2B, one classifier shared
across questions, is fitted on the training events (regularisation chosen by cross-validation within them)
and scored on validation. It reaches AUROC 0.915 on all 643 judgements; on the 611 that \gen{} answers it
reaches 0.922, above the scored generative model's 0.905, and catches 150 vs 136 at 24 false alarms.
Frame-embedding probes, also fitted on the training events (one classifier per question), are far weaker
(all 643 judgements: SigLIP~\citep{zhai2023siglip} 0.873, DINOv2~\citep{oquab2024dinov2} 0.850; macro AUROC 0.745 and 0.707), so
the probe's signal comes from the VLM reading the question against the frames, not from scene appearance.
On validation, decision training still adds 2.2 AUROC points ($+0.8$ to $+3.8$) and 5.5 macro BA points
over the probe.
Two earlier variants agree: a head trained on the frozen generative model, without LoRA, reached only
66.2 macro BA, and starting decision training from the generative model instead of the base model gave no
benefit (74.2 vs 74.7).

\begin{table}[t]
\centering
\small
\caption{Trained variants and frozen probes on all 643 validation judgements (216 positives), bf16
training-code evaluator. FA = false alarms at threshold 0.5 (of 427). The reference \ours{} was retrained in
the same run as the variants; the original run gave 74.7 / 79.2 / 0.936.}
\label{tab:ablate}
\setlength{\tabcolsep}{3.5pt}
\resizebox{\columnwidth}{!}{%
\begin{tabular}{@{}lccccc@{}}
\toprule
Variant & BA & Recall & FA & AUROC & ECE \\
\midrule
\ours{} (pointer head)        & 73.6 & 78.2 & 35 & 0.937 & 0.031 \\
LM-head readout, no head      & 74.0 & 76.9 & 33 & 0.930 & 0.039 \\
Raw (uncleaned) labels        & 73.6 & 74.5 & 26 & 0.936 & 0.034 \\
\midrule
Frozen 2B probe, shared       & 68.1 & 75.0 & 41 & 0.915 & 0.021 \\
Frozen 2B probe, per question & 66.5 & 72.7 & 37 & 0.906 & 0.016 \\
SigLIP frame probe            & 57.0 & 65.7 & 36 & 0.873 & 0.037 \\
DINOv2 frame probe            & 51.1 & 61.6 & 50 & 0.850 & 0.046 \\
\bottomrule
\end{tabular}}
\end{table}

\paragraph{Run-to-run noise.}
Four training runs of the decision model (seed 3407 twice, seeds 1 and 2) give validation macro BA 74.7,
73.6, 74.4 and 72.8 (mean 73.85, sample standard deviation 0.84, both from unrounded values), recall 79.2, 78.2, 77.3 and 76.4, and AUROC 0.936, 0.937, 0.937 and
0.935. Validation ranking is therefore stable across seeds, while thresholded metrics move by up to 2--3
points (macro BA range 1.9, recall range 2.8); differences between trained variants smaller than that should be read as noise. Held-out recall
varies much more across the same seeds (63.9--75.5, \cref{sec:heldout}), so seed variance on validation
understates it on new data.

\subsection{Cross-question order effects}
\label{sec:order}
Because questions in one pass see each other's text (\cref{sec:method}), the order in which they are
asked can change a verdict. We re-ran every validation event with its questions in 10 random orders, and
once with each question in its own request, and compared with the fixed sorted order used in serving. To
separate order effects from numerical noise in batched FP8 inference, we also re-sent the identical
sorted request twice. All runs here use the decision model's second FP8 build, served in vLLM on the RTX PRO 5000, and all 643
validation judgements, so macro BA differs from \cref{tab:main} (611 judgements, L40S build) and
\cref{tab:ablate} (bf16 evaluator averaging both option orders).

Re-sending the same request flipped 4 of 1,286 verdicts (0.3\%, Wilson 95\% [0.1, 0.8]) with a mean
absolute change in $P(\text{Yes})$ of 1.0 point (at most 13.8). Changing the order flipped 114 of 6,215 comparisons (1.8\% [1.5, 2.2]; 10 orders $\times$ 643
judgements, less the 215 where a random order equalled the sorted one)
with a mean change of 3.3 points, and a small position trend: a question asked first scores 2.1 points
lower on average, one asked seventh 2.0 points higher. Asking each question alone flipped 12 of 643
(1.9\%) and did not help: macro BA $-0.2$ and recall $-2.3$ points relative to the joint pass. Joint
questions therefore cost little accuracy while sharing one image prefill across all questions. The fixed
sorted order is not a favourable choice: it gave the lowest macro BA of the 11 orders (74.2, against
75.2--77.1 for every random order), so averaging over several orders might help; we did not test this.

%% file: sections/discussion.tex
\section{Discussion}
\label{sec:discussion}

\paragraph{Why the validation advantage did not hold.}
Three properties of the validation set could have favoured the decision model, and the held-out set
removes each of them. Its gold labels preferred focused verdicts over JSON ones, which penalised a JSON-answering baseline
(\cref{sec:prompt}). Model variants and thresholds were chosen on it. And it uses the same twenty question
wordings the decision model was trained on, although restoring those wordings on held-out events (Test~2)
does not bring the advantage back. On held-out events, with a single label per judgement and new
wording, we detect no ranking difference between the two fine-tunes, and both sit only a few AUROC points
above the untuned backbone. Both fine-tuned models also score lower on held-out events (AUROC 0.79--0.83, against 0.90--0.94 on
validation), so the held-out set is harder in its own right. The ablations remain informative about
\emph{how} a decision model learns: the pointer head itself is interchangeable with the model's own
\texttt{Yes}/\texttt{No} logits, label cleaning mainly moves the default threshold, and a frozen-backbone probe
already ranks validation events well. They do not show that a decision objective extracts more from the
backbone than generative training does on new data.

\paragraph{What a decision model buys.}
With no detectable accuracy difference, the decision model is cheaper and easier to operate. It answers an
event's whole checklist in one prefill, 3.6$\times$ faster than the generative model's JSON answer (which
includes a short description) and with 2.1$\times$ its throughput. It returns a finer-grained probability
for every question, so the operating point can be set per question; its default sits at higher
recall than the JSON-prompted model (9--11 more points, for 15--19 false alarms against 5), although at
that model's 5 false alarms it catches 20--24 fewer positives. On 37 unseen phrasings it showed no
detectable difference from a generative model trained on many phrasings. This matches the conclusion of an audit of text decision
models~\citep{tang2026audit}: the gains are in latency and cost, not accuracy.

\paragraph{In practice.}
The two models are complementary. A decision model is a fast checker for a fixed checklist, while the
generative model describes, counts and localises, which the decision model cannot do. A practical system can
run the decision model on every event and the generative model only on events that fire. Label definitions
may matter more than the readout: on ``idle'' both fine-tunes were far more conservative than the untuned
model, consistent with the narrower definition in our training checklist.

\paragraph{Evaluating decision models.}
Our own trajectory, from a clear validation advantage to parity on held-out events, suggests a protocol for
this line of work: compare against a generative baseline that is also given a score, under every prompt form
it supports; report ranking metrics and recall at matched false alarms rather than default-threshold
accuracy; and confirm on held-out data with a single label per judgement and several training seeds.

\section{Conclusion}
\label{sec:conclusion}
A single-pass decision model adapted to a 2B hybrid VLM answers a whole checklist of yes/no questions about
a multi-frame warehouse event in one forward pass. On the validation set used to build it, it caught clearly
more events than a generative fine-tune at equal false alarms. On held-out events with new wording and
three training seeds, that accuracy advantage does not hold: we detect no difference in how the two models
rank events. What holds is cost and control: no detectable accuracy difference at 3.6$\times$ lower latency
and 2.1$\times$ the throughput of the JSON-prompted model,
with a per-question score that can be thresholded. For checklist monitoring, deciding instead of generating
is a cheaper way to reach the accuracy we measured for generation, and claims of more than that should be checked on held-out data.